\documentclass[letterpaper]{article} 
\usepackage{aaai2027}  
\usepackage[hyphens]{url}  
\usepackage{graphicx} 
\usepackage{natbib}  
\usepackage{caption} 
\usepackage{algorithm}
\usepackage{algorithmic}
\usepackage{amsmath}

\usepackage{booktabs}

\title{From Aggregation to Evolution: Difference-Aware Reaction-Diffusion for Infrared and Visible Image Fusion}
\author{
    Zifan Ye\textsuperscript{\rm 1},
    Yiming Sun\textsuperscript{\rm 1,2}\corresponding,
    Jianyu Miao\textsuperscript{\rm 3}
}
\affiliations{
    \textsuperscript{\rm 1}School of Automation, Southeast University\\
    \textsuperscript{\rm 2} Hebei Key Laboratory of Low-Altitude Airspace Management and Embodied Intelligent Technology and Equipment\\
    \textsuperscript{\rm 3}School of Artificial Intelligence and Big Data, Henan University of Technology\\
    \{yezifan, sunyiming\}@seu.edu.cn, jymiao@haut.edu.cn
}

\begin{document}

\maketitle

\begin{abstract}
Infrared and visible image fusion aims to integrate complementary observations from heterogeneous sensors into a unified representation that benefits both human perception and downstream vision systems. Most existing deep fusion methods formulate this task as direct feature aggregation through concatenation, weighting, or attention-based interaction, which focuses on what information to select but provides limited explicit modeling of how information propagates spatially and progressively changes the state of each modality. In this paper, we reformulate infrared and visible image fusion as a difference-controlled reaction-diffusion process, where cross-modal differences serve as an active control field rather than a passive auxiliary feature. We propose DARD, a Difference-Aware Reaction-Diffusion framework that constructs a hierarchical Signed-Magnitude Difference Context encoding both the direction and magnitude of cross-modal differences. SMDC first drives Difference-Guided Modulation to enhance discrepancy-relevant modality features and then controls a learnable Reaction-Diffusion cell that jointly governs evolution rates, directional spatial diffusion, and cross-modal reaction. Extensive experiments validate our method's state-of-the-art performance in fusion and downstream tasks.
\end{abstract}


\section{Introduction}

Infrared and visible image fusion integrates complementary sensor observations into a unified representation for human perception and a range of downstream vision systems \cite{ijcai2024p146}. Visible images provide rich textures, colors, and structural details, whereas infrared images highlight thermal targets under darkness, fog, and other adverse conditions. Because neither modality fully describes complex scenes, effective fusion should preserve visible details and thermal saliency while producing discriminative features for high-level tasks such as semantic segmentation \cite{liu2023multi,liu2023lightweight,han2022deep,sun2022detfusion}. Reconciling these objectives is challenging because the modalities differ in imaging mechanisms, intensity distributions, and information content.
\begin{figure}[t]
	\centering
	\includegraphics[width=1.0\linewidth]{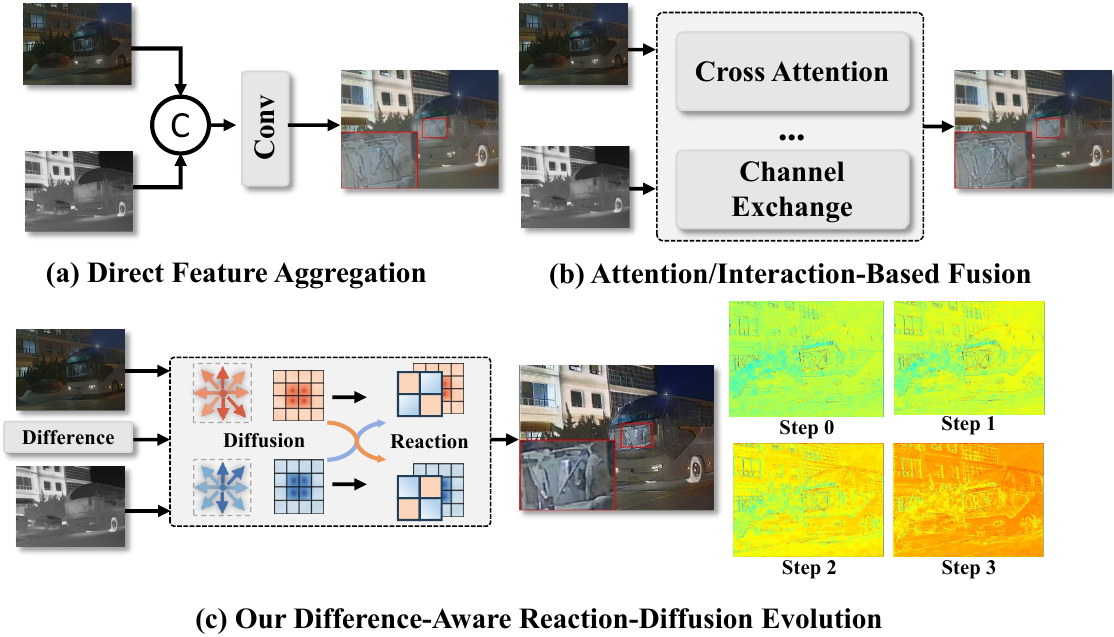}    
	\caption{Comparison of multimodal feature fusion paradigms. (a) Direct aggregation combines modality-specific features through one-shot concatenation, summation, or weighting. (b) Interaction-based methods model cross-modal dependencies through attention or related operators. (c) Our proposed difference-aware reaction-diffusion evolution progressively updates two coupled modality states through spatial propagation and bidirectional cross-modal reaction, with the difference context serving as a control field.}
	\label{fig:motivation}
\end{figure}
Early deep fusion methods aggregate modality-specific features through concatenation, summation, decomposition, or weighting rules \cite{li2018densefuse,xu2020u2fusion,zhang2020ifcnn,zhao2020didfuse,li2021rfn}, while recent approaches use attention, state-space modeling, and high-order interaction to model long-range dependencies and cross-modal correlations \cite{zhao2023interactive,xie2024fusionmamba,zhang2024mrfs,zhao2024equivariant,wang2025highlight,sun2025task,wang2025multi,sun2026ctrlfuse,sun2026tedfuse}. Despite improved fusion quality, most methods still map two representations to a fused one through one or more feed-forward interaction blocks. They emphasize what information to select, with limited explicit modeling of how information propagates spatially and progressively changes each modality state. Correlation-dominated interaction may also favor shared responses while underusing modality-specific discrepancies that reveal thermal saliency, illumination variations, and fine visible textures.

Cross-modal discrepancy is therefore not merely a residual feature; it may indicate where and how strongly the sensors disagree and can determine their information exchange. Difference-aware methods explicitly extract such discrepancies \cite{yan2026atfusion}, while high-order interaction methods progressively evolve multimodal features \cite{zheng2024probing}; however, these operations are usually separated. Discrepancy cues are typically injected as features or attention maps instead of serving as a fusion field that governs the complete interaction process. This motivates a central question: \textbf{Can cross-modal discrepancy modeling be unified with spatial propagation and inter-modal exchange in progressive fusion?}

Reaction-diffusion provides a natural computational perspective. Diffusion models spatial transport within a state and can propagate information along homogeneous regions while respecting structural boundaries through anisotropic conductance \cite{perona1990scale}; reaction models local coupling between interacting states. Treating visible and infrared representations as coupled states therefore enables structure-aware propagation within each modality and bidirectional cross-modal compensation. Unlike conventional PDE-based fusion, which decomposes source images into spatial-frequency components before applying separate fusion rules \cite{guo2023multi}, we use reaction-diffusion as a learnable, difference-conditioned computational prior.

Based on this idea, we propose \textbf{DARD}, a Difference-Aware Reaction-Diffusion framework that elevates cross-modal discrepancy from a passive observation to an active control signal. At each encoder stage, a shared-weight latent pathway maps both modalities into a comparable space and constructs a Signed-Magnitude Difference Context (SMDC) from their signed and absolute differences. The two components encode the direction and magnitude of modality deviation, respectively. SMDC first drives Difference-Guided Modulation (DGM) to enhance discrepancy-relevant modality features and then controls their evolution in a Difference-Controlled Reaction-Diffusion (DCRD) cell. The modulated features initialize two latent states that are progressively updated over a small number of steps. Specifically, SMDC determines spatially adaptive evolution rates and diffusion coefficients, controls an eight-direction conductance field, and biases cross-modal reaction terms. The resulting dynamics govern where information propagates, how fast each state evolves, and what complementary content is exchanged. DARD thereby replaces static aggregation with spatially adaptive, difference-controlled state evolution for hierarchical perception.

Our main contributions are summarized as follows:
\begin{itemize}
\item We introduce a difference-aware dynamic formulation that recasts infrared-visible fusion as the progressive evolution of coupled modality states rather than direct feature aggregation.
\item We develop SMDC and DGM to encode the direction and magnitude of cross-modal discrepancy and modulate modality-specific features before fusion.
\item We design a DCRD cell in which SMDC controls evolution rates, directional spatial diffusion, and cross-modal reaction. Extensive experiments demonstrate state-of-the-art performance in fusion and downstream tasks.
\end{itemize}

\begin{figure*}[t]
	\centering
	\includegraphics[width=1.0\linewidth]{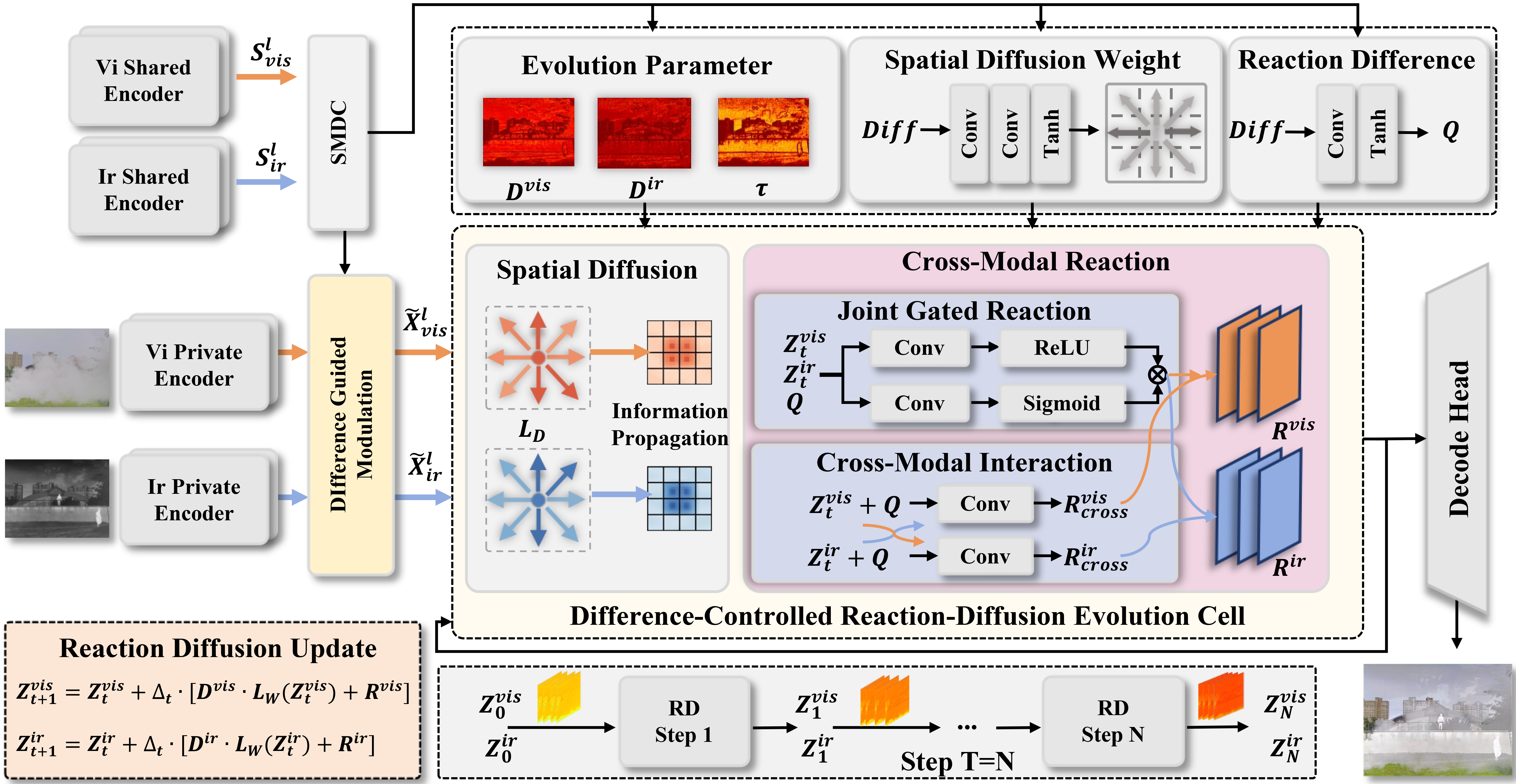} 
	\caption{Architecture of DARD. At each stage, modality-specific encoders extract private visible and infrared features, while shared-weight encoders construct the Signed-Magnitude Difference Context (SMDC) from their signed and absolute differences. SMDC first guides Difference-Guided Modulation (DGM) and then predicts modality-dependent diffusion coefficients and step sizes, directional diffusion weights, and the reaction difference that control the Difference-Controlled Reaction-Diffusion (DCRD) cell. The modulated modality states are iteratively updated through spatial diffusion and cross-modal reaction before the decode head reconstructs the fused image.}
	\label{fig:Framework}
\end{figure*}

\section{Related Work}

\subsection{Multi-Modal Image Fusion}

Early deep fusion methods encode each modality separately and merge their features with static operators such as concatenation, summation, or norm-based aggregation. DenseFuse combines densely extracted features using hand-crafted rules, whereas IFCNN provides a general convolutional framework with adaptive fusion strategies \cite{li2018densefuse,zhang2020ifcnn}. DIDFuse separates base and detail components, and RFN-Nest learns residual fusion within a nested encoder-decoder architecture \cite{zhao2020didfuse,li2021rfn}. U2Fusion estimates source-image importance, while NestFuse learns spatial- and channel-adaptive weighting \cite{xu2020u2fusion,li2020nestfuse}. Although efficient, these schemes provide limited explicit cross-modal interaction.

Generative approaches offer alternative fusion paradigms. FusionGAN uses adversarial learning to generate images with enhanced infrared saliency \cite{ma2019fusiongan}, while DDFM and Diff-IF formulate fusion through diffusion-based denoising and fusion knowledge priors \cite{zhao2023ddfm,yi2024diff}. These methods progressively recover a fused image through iterative denoising, whereas our reaction-diffusion formulation directly evolves coupled modality states through learned spatial propagation and cross-modal reaction.

Attention-based methods \cite{vaswani2017attention} learn richer inter-modal dependencies. SwinFusion combines intra-domain self-attention with inter-domain cross-attention, Interactive Feature Embedding learns inter-modal feature exchange, ATFusion injects discrepancy information through alternating cross-attention, and CDDFuse decomposes correlated global and uncorrelated local features \cite{ma2022swinfusion,zhao2023interactive,yan2026atfusion,zhao2023cddfuse}. Beyond attention weighting, FusionMamba, MambaDFuse, and DIFF-MF enhance multimodal features with state-space blocks \cite{xie2024fusionmamba,li2024mambadfusemambabaseddualphasemodel,sun2026diffmf}; DCEvo couples fusion and task features \cite{liu2025dcevo}, while SHIP progressively evolves complementary cues through high-order interaction \cite{zheng2024probing}. Nevertheless, discrepancy modeling and progressive interaction generally remain separate. DARD instead uses cross-modal differences to control spatial propagation and bidirectional interaction throughout state evolution.

\subsection{Reaction-Diffusion and PDE-Inspired Learning}


Reaction-diffusion systems describe the evolution of coupled states through two complementary processes: diffusion transports information across space, whereas reaction governs local interactions among states. Perona and Malik introduced spatially varying anisotropic diffusion to encourage intra-region smoothing while preserving structural boundaries \cite{perona1990scale}. Chen and Pock later developed trainable nonlinear reaction-diffusion for image restoration, and PDE-Net showed that differential operators and nonlinear responses can be jointly learned within feed-forward networks \cite{chen2016trainable,long2018pdenetlearningpdesdata}. For infrared and visible fusion, prior PDE methods decompose source images into multi-scale layers before applying separate fusion rules \cite{guo2023multi}. In contrast, DARD treats reaction-diffusion as a learnable, difference-conditioned computational prior embedded in hierarchical feature learning, jointly modeling spatial propagation and cross-modal interaction between coupled modality states.

\section{Method}

\subsection{Overview}

The overall architecture of our proposed method is illustrated in Fig.~\ref{fig:Framework}. DARD consists of two modality-specific encoding streams, a shared-weight difference pathway, stage-wise DGM and DCRD cells, and a multi-scale reconstruction head. At stage $l\in\{1,\ldots,L\}$, the modality-specific encoders extract private features $X_m^l$, while the shared-weight pathway produces comparable context representations $S_m^l$, where $m\in\{\mathrm{vis},\mathrm{ir}\}$. Their signed and absolute differences are combined to construct the SMDC, denoted by $\mathbf{Diff}^{\,l}$.

At each stage, SMDC serves as a unified control signal throughout the fusion process. It first guides DGM to enhance difference-relevant responses in the modality-specific features. The modulated features then initialize two coupled states in the DCRD cell, where $\mathbf{Diff}^{\,l}$ jointly controls the evolution rate, directional spatial diffusion, and cross-modal reaction. After iterative bidirectional evolution, an asymmetric infrared-to-visible readout produces a single fused feature $F^l$. Finally, the multi-scale features $\{F^l\}_{l=1}^{L}$ are progressively aggregated to reconstruct the fused image $\widehat I$. 



\subsection{Hierarchical Difference Encoding}
Modality-specific encoders preserve complementary cues from the two sensors, but the resulting features are formed in different representation spaces and are therefore not directly comparable. We introduce Hierarchical Difference Encoding to construct an explicit difference signal in a shared representation space at every encoder stage. This design captures both the direction and strength of cross-modal discrepancy and provides a unified context for adapting the modality-private features before fusion.

\paragraph{Signed-Magnitude Difference Context.}
To this end, the context encoder shares one set of weights across the two modalities and performs stage-wise encoding as
\begin{equation}
S_m^l = E_s^l(S_m^{l-1}), \qquad
m\in\{\mathrm{vis},\mathrm{ir}\},
\label{eq:shared_context}
\end{equation}
where $E_s^l$ denotes the shared weights transformation at stage $l$. We first compute the signed difference
\begin{equation}
\Delta^l = S_{\mathrm{vis}}^l-S_{\mathrm{ir}}^l,
\end{equation}
and then construct SMDC as
\begin{equation}
\mathbf{Diff}^{\,l}
=
\operatorname{Concat}\left(\Delta^l,\left|\Delta^l\right|\right).
\label{eq:smdc}
\end{equation}
The signed component retains the direction of the modality deviation, indicating which modality produces the stronger response, whereas the magnitude component measures the strength of their discrepancy irrespective of direction. Constructing $\mathbf{Diff}^{\,l}$ at every stage provides difference cues from local appearance to high-level information.

\paragraph{Difference-Guided Modulation.}
The private modality features are first extracted as
\begin{equation}
X_m^l = E_m^l(\widetilde X_m^{l-1}),
\end{equation}
where $E_m^l$ is modality specific and $\widetilde X_m^{l-1}$ denotes features modulated from the previous stage. DGM predicts an independent modulation map for each modality:
\begin{equation}
G_m^l
=
\sigma\!\left(\phi_m^l(\mathbf{Diff}^{\,l})\right),
\label{eq:dgm_gate}
\end{equation}
where $\phi_m^l$ consists of two point-wise convolutions with normalization and a nonlinear activation. The modulated feature is
\begin{equation}
\widetilde X_m^l
=
X_m^l\odot G_m^l+X_m^l.
\label{eq:dgm}
\end{equation}

Here $G_m^l$ serves as a gating mechanism to modulate the extracted features. The modality-specific mappings $\phi_{\mathrm{vis}}^l$ and $\phi_{\mathrm{ir}}^l$ allow an identical difference pattern to induce different responses in the two branches.

\subsection{Difference-Controlled Reaction-Diffusion Cell}

Reaction-diffusion dynamics provide a compact formulation for describing the evolution of coupled states. A generic reaction-diffusion system can be written as
\begin{equation}
\begin{aligned}
\frac{\partial u}{\partial t}
&=
d_u\nabla^2u+f(u,v),\\
\frac{\partial v}{\partial t}
&=
d_v\nabla^2v+g(u,v),
\end{aligned}
\label{eq:generic_rd}
\end{equation}
where the diffusion terms govern spatial transport within individual states, whereas the reaction terms characterize their local interactions. This functional decomposition, motivates our fusion design.

We reinterpret and reinstantiate its constituent operations for cross-modal feature fusion. Taking the $l$-th encoder stage as an example, the visible and infrared representations are treated as two coupled latent states. The conventional isotropic diffusion operator is replaced with learnable directional propagation, while the reaction functions are reformulated as bidirectional cross-modal feature exchange. Moreover, the diffusion strengths, evolution step size, directional conductance, and reaction bias are adaptively controlled by the difference context. This results in a difference-controlled state evolution process tailored to multimodal fusion. The two modality states are initialized from the difference-modulated features:
\begin{equation}
Z_0^{\mathrm{vis}}
=P_{\mathrm{vis}}(\widetilde X_{\mathrm{vis}}),
\qquad
Z_0^{\mathrm{ir}}
=P_{\mathrm{ir}}(\widetilde X_{\mathrm{ir}}),
\label{eq:state_init}
\end{equation}
where $P_{\mathrm{vis}}$ and $P_{\mathrm{ir}}$ are learnable point-wise projections. A context projection $Q=\psi(\mathbf{Diff})$ supplies the compact condition used by the evolution cell.

\paragraph{Adaptive evolution parameters.}
From $Q$, a parameter predictor estimates two positive diffusion coefficients and an evolution step size:
\begin{equation}
\begin{split}
D^m &= D_0^m\left(0.5+\sigma(a_m)\right),\\
\tau &= \operatorname{clip}\!\left(
\tau_0\left(0.5+\sigma(a_\tau)\right),\epsilon,\tau_{\max}
\right),
\end{split}
\label{eq:adaptive_parameters}
\end{equation}
where $(a_{\mathrm{vis}},a_{\mathrm{ir}},a_\tau)$ are spatial maps predicted from $Q$. The positive, bounded parameterization yields spatially adaptive evolution while preventing an excessively large update step.

\paragraph{Directional spatial diffusion.}
SMDC further predicts a channel-wise conductance field for eight spatial directions:
\begin{equation}
W = 1+\tanh\!\left(\phi_W(\mathbf{Diff})\right).
\label{eq:conductance}
\end{equation}
For a location $p$ and its neighbor offsets $\{\delta_k\}_{k=1}^{8}$, the resulting anisotropic operator is
\begin{equation}
\mathcal L_W(Z_t^m)(p)
=
\sum_{k=1}^{8}
W_k(p)\odot
\left[
Z_t^m(p+\delta_k)-Z_t^m(p)
\right].
\label{eq:directional_diffusion}
\end{equation}
Unlike isotropic smoothing, the learned directional conductance determines where and along which direction information is transported within each modality state.

\paragraph{Cross-modal reaction.}
Diffusion models spatial propagation within a modality, while reaction determines local exchange between modalities. Let
\begin{equation}
H_t=\operatorname{Concat}
\left(Z_t^{\mathrm{vis}},Z_t^{\mathrm{ir}},Q\right).
\end{equation}
A joint gated pathway first models their coupled response:
\begin{equation}
R_{\mathrm{joint}}
=
P_o\!\left(
\rho(P_f(H_t))\odot\sigma(P_g(H_t))
\right),
\label{eq:joint_reaction}
\end{equation}
where $\rho$ denotes ReLU. In parallel, two directional projections implement explicit infrared-to-visible and visible-to-infrared compensation. Together with a difference-induced bias
\begin{equation}
B_{\mathrm{diff}}
=
\tanh\!\left(\phi_B(\mathbf{Diff})\right),
\end{equation}
the reaction term for modality $m$ is
\begin{equation}
R^m
=
R_{\mathrm{joint}}^m
+R_{\mathrm{cross}}^m
+B_{\mathrm{diff}}^m.
\label{eq:reaction}
\end{equation}

\paragraph{Iterative state evolution.}
At evolution step $t$, the two states are updated by
\begin{equation}
\begin{aligned}
Z_{t+1}^{m}
={}&
Z_t^{m}
+\tau\big[
D^{m}\mathcal L_W(Z_t^{m})\\
&\quad+
R^{m}\!\left(
Z_t^{\mathrm{vis}},Z_t^{\mathrm{ir}},\mathbf{Diff}
\right)
\big],
\qquad m\in\{\mathrm{vis},\mathrm{ir}\}.
\end{aligned}
\label{eq:dcrd_update}
\end{equation}
The shared cell parameters are unrolled for $N$ steps, progressively alternating spatial propagation and local cross-modal exchange.

\subsection{Reconstruction}

After the bidirectional evolution, we use the visible state as the structural and chromatic carrier and inject complementary infrared content. Specifically,
\begin{equation}
\begin{split}
A_N &=
\operatorname{Concat}
\left(Z_N^{\mathrm{vis}},Z_N^{\mathrm{ir}},Q\right),\\
G_{\mathrm{ir}\rightarrow\mathrm{vis}}
&=\sigma(P_r^g(A_N)),\\
C_{\mathrm{ir}\rightarrow\mathrm{vis}}
&=\tanh(P_r^c(A_N)),\\
F^l
&=
\widetilde X_{\mathrm{vis}}
+Z_N^{\mathrm{vis}}
+G_{\mathrm{ir}\rightarrow\mathrm{vis}}
\odot C_{\mathrm{ir}\rightarrow\mathrm{vis}}.
\end{split}
\label{eq:asymmetric_readout}
\end{equation}

This operation converts the two evolved modality states at each scale into a single-stream fused feature while preserving the bidirectional interaction performed inside the DCRD cell. The four stage-wise fused features $\{F^l\}_{l=1}^{4}$ are then fed into a decode head $Dec$ to produce the final fused image:
\begin{equation}
\widehat I
=
Dec\!\left(F^1,F^2,F^3,F^4\right).
\label{eq:decode_head}
\end{equation}

The decode head consists of four visual state-space blocks processing the stage-wise fused features into final output.


\begin{figure*}[t]
    \centering
    \includegraphics[width=1.0\linewidth]{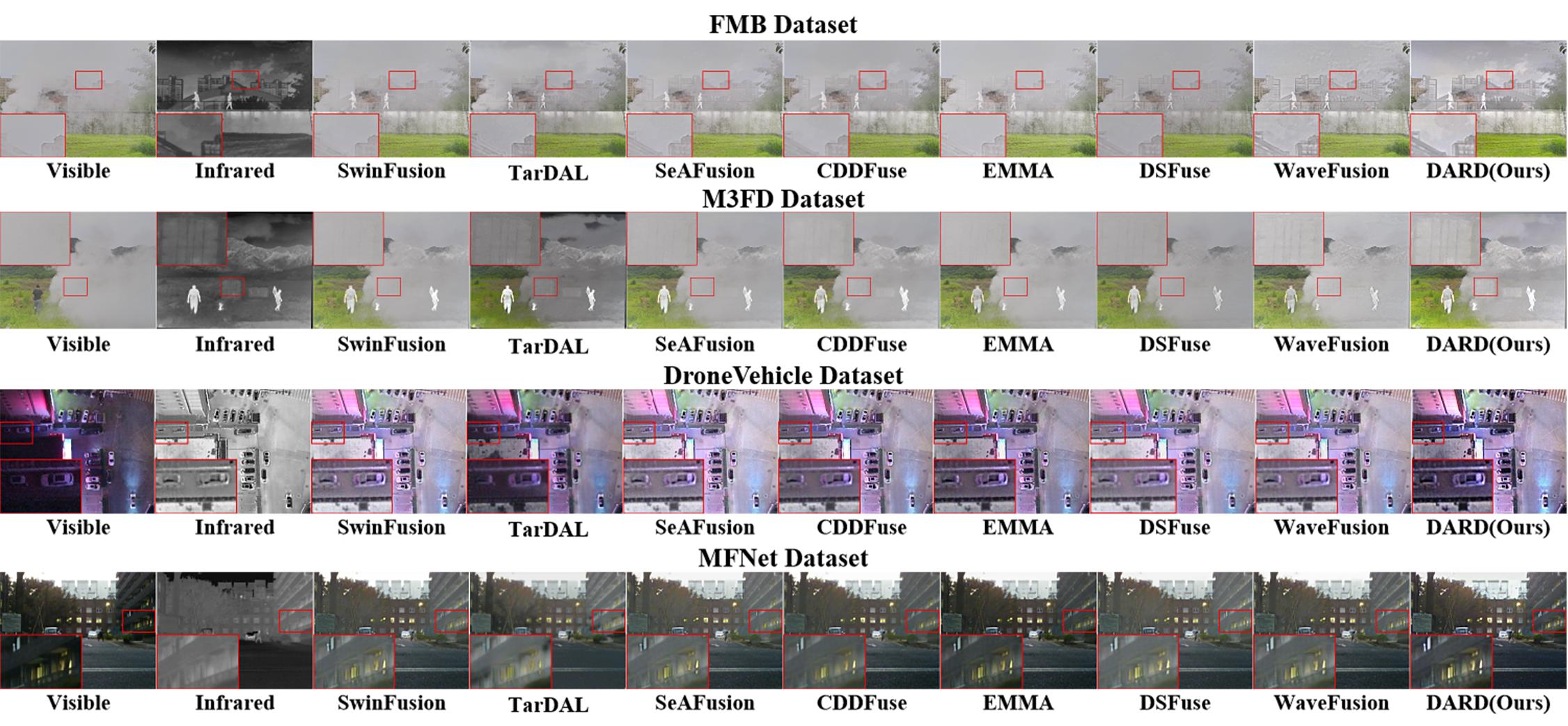}
    \caption{Qualitative comparisons across four datasets. Red boxes highlight representative areas obscured by smoke and structural details in the low-light regions.}
    \label{fig:fmb_qualitative}
\end{figure*}

\begin{table}[!ht]
    \centering
    {\scriptsize
    \setlength{\tabcolsep}{5pt}
    \renewcommand{\arraystretch}{0.98}
    \begin{tabular}{@{}lccccccc@{}}
        \toprule
        \multicolumn{8}{c}{Dataset: FMB } \\
        Method & EN & SD & SF & SCD & AG & CC & MS-SSIM \\
        \midrule
        SwinFusion & 6.673 & 35.382 & 13.515 & 1.562 & 4.040 & 0.622 & 1.043 \\
        TarDAL & \textbf{6.918} & \textbf{40.951} & 11.195 & 1.546 & 3.360 & 0.587 & 1.005 \\
        SeAFusion & 6.750 & 36.157 & 13.877 & 1.596 & 4.262 & 0.622 & \underline{\textbf{1.081}} \\
        CDDFuse & 6.774 & \underline{37.061} & 14.584 & \underline{1.623} & 4.301 & \underline{0.631} & \textbf{1.079} \\
        EMMA & 6.773 & 36.799 & \textbf{14.998} & 1.504 & \textbf{4.675} & 0.606 & 1.052 \\
        DSFuse & 6.580 & 32.513 & 13.312 & 1.412 & 3.915 & 0.594 & 1.067 \\
        WaveFusion & \underline{6.840} & 36.538 & \underline{14.909} & \textbf{1.649} & \underline{4.461} & \textbf{0.632} & 1.053 \\
        \textbf{DARD} & \underline{\textbf{7.15}} & \underline{\textbf{43.803}} & \underline{\textbf{17.976}} & \underline{\textbf{1.848}} & \underline{\textbf{5.594}} & \underline{\textbf{0.654}} & \underline{1.078} \\
        \midrule
        \multicolumn{8}{c}{Dataset: M$^{3}$FD } \\
        Method & EN & SD & SF & SCD & AG & CC & MS-SSIM \\
        \midrule
        SwinFusion & 6.79 & 35.836 & 13.685 & 1.563 & 4.603 & 0.521 & 1.010 \\
        TarDAL & \textbf{7.10} & \textbf{41.296} & 12.595 & 1.558 & 4.210 & 0.513 & 0.944 \\
        SeAFusion & 6.85 & 35.432 & 13.955 & 1.586 & 4.770 & 0.525 & \underline{1.038} \\
        CDDFuse & 6.90 & 37.239 & 14.775 & \textbf{1.648} & 4.862 & \textbf{0.536} & \textbf{1.043} \\
        EMMA & 6.92 & \underline{38.255} & \underline{15.227} & 1.494 & \textbf{5.328} & 0.503 & 1.017 \\
        DSFuse & 6.73 & 33.116 & 13.229 & 1.293 & 3.884 & 0.467 & 0.841 \\
        WaveFusion & \underline{6.98} & 37.216 & \textbf{15.881} & \underline{1.616} & \underline{5.211} & \underline{0.530} & 1.007 \\
        \textbf{DARD} & \underline{\textbf{7.16}} & \underline{\textbf{42.619}} & \underline{\textbf{18.503}} & \underline{\textbf{1.835}} & \underline{\textbf{6.446}} & \underline{\textbf{0.569}} & \underline{\textbf{1.045}} \\
        \midrule
        \multicolumn{8}{c}{Dataset: DroneVehicle } \\
        Method & EN & SD & SF & SCD & AG & CC & MS-SSIM \\
        \midrule
        SwinFusion & \underline{7.40} & \textbf{49.594} & 19.226 & 1.416 & \textbf{7.286} & 0.717 & \underline{1.199} \\
        TarDAL & 7.27 & 46.133 & 14.991 & 1.139 & 5.316 & 0.698 & 1.104 \\
        SeAFusion & \textbf{7.42} & \underline{48.753} & 19.055 & 1.381 & 7.131 & 0.708 & 1.176 \\
        CDDFuse & 7.36 & 46.734 & \underline{19.523} & \textbf{1.466} & 6.857 & \textbf{0.741} & \textbf{1.220} \\
        EMMA & 7.38 & 46.018 & 18.063 & \underline{1.436} & 6.944 & \underline{0.740} & \underline{\textbf{1.221}} \\
        DSFuse & 7.32 & 44.862 & 16.576 & 1.057 & 6.156 & 0.682 & 1.151 \\
        WaveFusion & \underline{7.40} & 48.059 & \textbf{20.164} & 1.364 & \underline{7.214} & 0.707 & 1.195 \\
        \textbf{DARD} & \underline{\textbf{7.57}} & \underline{\textbf{59.010}} & \underline{\textbf{21.454}} & \underline{\textbf{1.726}} & \underline{\textbf{8.235}} & \underline{\textbf{0.747}} & 1.179 \\
        \midrule
        \multicolumn{8}{c}{Dataset: MFNet } \\
        Method & EN & SD & SF & SCD & AG & CC & MS-SSIM \\
        \midrule
        SwinFusion & 6.464 & 35.484 & 11.235 & 1.473 & 3.649 & 0.555 & \textbf{0.997} \\
        TarDAL & 6.551 & 34.490 & 9.847 & 1.521 & 3.058 & \textbf{0.566} & 0.961 \\
        SeAFusion & 6.420 & 34.008 & 11.290 & 1.480 & 3.617 & \underline{0.563} & 0.980 \\
        CDDFuse & 6.494 & \underline{38.087} & 11.677 & \underline{1.539} & 3.636 & 0.554 & 0.990 \\
        EMMA & \textbf{6.612} & \textbf{40.320} & \underline{12.228} & 1.462 & \underline{4.002} & 0.537 & 0.988 \\
        DSFuse & 6.430 & 33.018 & 10.863 & 1.412 & 3.456 & 0.554 & \underline{0.995} \\
        WaveFusion & \underline{\textbf{6.750}} & 37.857 & \textbf{12.738} & \textbf{1.561} & \textbf{4.154} & \underline{\textbf{0.571}} & 0.949 \\
        \textbf{DARD} & \underline{6.61} & \underline{\textbf{42.296}} & \underline{\textbf{14.578}} & \underline{\textbf{1.696}} & \underline{\textbf{4.656}} & 0.559 & \underline{\textbf{1.012}} \\
        \bottomrule
    \end{tabular}}
    \caption{Quantitative comparison on four infrared-visible fusion datasets. Bold and underlined values indicate the \underline{\textbf{best results}}, bold values indicate the  \textbf{second-best results}, and underlined values indicate the \underline{third-best results}.}
    \label{tab:fusion_comparison}
\end{table}

\section{Experiments}
\label{sec:experiments}

\subsection{Experimental Settings}

\noindent\textbf{Datasets and protocols.}
We train DARD only on the FMB dataset~\cite{liu2023multi} and follow its official data partition. The official set of 280 image pairs is held out for testing, while the remaining pairs are used for training and validation. To evaluate cross-dataset generalization, the model trained on FMB is directly applied to M$^{3}$FD~\cite{liu2022target}, DroneVehicle~\cite{sun2022drone}, and MFNet~\cite{ha2017mfnet}. No fine-tuning or parameter adaptation is performed on these three datasets. For M$^{3}$FD and DroneVehicle, we both use 300 image pairs for evaluation. 
For MFNet, we use the official test set of the fusion task for evaluation.

\noindent\textbf{Implementation details.}
The experiments are conducted on NVIDIA GeForce RTX 5090 with PyTorch 2.8 and CUDA 12.8. The batch size is 8. We optimize the network for 300 epochs using AdamW with an initial learning rate of $6\times10^{-5}$ and a weight decay of $10^{-2}$. 

\noindent\textbf{Compared methods.}
We compare DARD with seven representative fusion methods: SwinFusion~\cite{ma2022swinfusion}, TarDAL~\cite{liu2022target}, CDDFuse~\cite{zhao2023cddfuse}, EMMA~\cite{zhao2024equivariant}, DSFuse~\cite{yang2025dsfuse}, WaveFusion~\cite{wang2025wavefusion}, and SeAFusion~\cite{tang2022image}. We use the publicly released implementations and recommended checkpoints of the compared methods.

\noindent\textbf{Evaluation metrics.}
We evaluated the performance of the proposed method based on qualitative and quantitative results. The qualitative evaluation is mainly based on the visual effect of the fused image. A good fused image needs to have complementary information from multi-modal images. The quantitative evaluation mainly uses quality evaluation metrics to measure the performance of image fusion. We selected $7$ popular metrics including entropy (EN), standard deviation (SD), spatial frequency (SF), the sum of correlations of differences (SCD), average gradient (AG), correlation coefficient (CC), and multi-scale structural similarity (MS-SSIM). 


\subsection{Evaluation on Fusion Performance}

\noindent\textbf{Quantitative comparison.}
Table~\ref{tab:fusion_comparison} reports the quantitative comparison on FMB, M$^{3}$FD, DroneVehicle, and MFNet. On the FMB datasets, DARD has the best performance on six of the seven metrics and remains among the top three on MS-SSIM. When directly transferred to M$^{3}$FD without fine-tuning, DARD achieves the best performance across all evaluated metrics. It also performs well on six metrics on DroneVehicle, demonstrating robust generalization to the distinct UAV viewpoint. On the MFNet dataset, DARD obtains the best results on SD, SF, SCD, AG, and MS-SSIM, while remaining competitive on EN and CC.

\noindent\textbf{Qualitative comparison.}
Fig.~\ref{fig:fmb_qualitative} present qualitative comparisons on FMB, M$^{3}$FD, DroneVehicle, and MFNet, respectively. As shown in Fig.~\ref{fig:fmb_qualitative}, DARD effectively integrates complementary texture and structural information from the visible and infrared modalities. In particular, even in regions heavily obscured by smoke, the fused result retains discernible building contours and rich scene information, demonstrating that the infrared cues compensate for visibility degradation without sacrificing visible-spectrum textures. On DroneVehicle, Fig.~\ref{fig:fmb_qualitative} illustrates that DARD effectively preserves the structural information of the vehicle while enhancing the visibility of the surrounding environment. On MFNet, Fig.~\ref{fig:fmb_qualitative} shows that DARD produces a fused image with favorable global contrast while enhancing texture details in dark regions of the visible image. The magnified building region exhibits clearer edges and local structures, resulting in improved visibility without disrupting the overall brightness distribution.

\begin{figure}[t]
    \centering
    \includegraphics[width=1.0\linewidth]{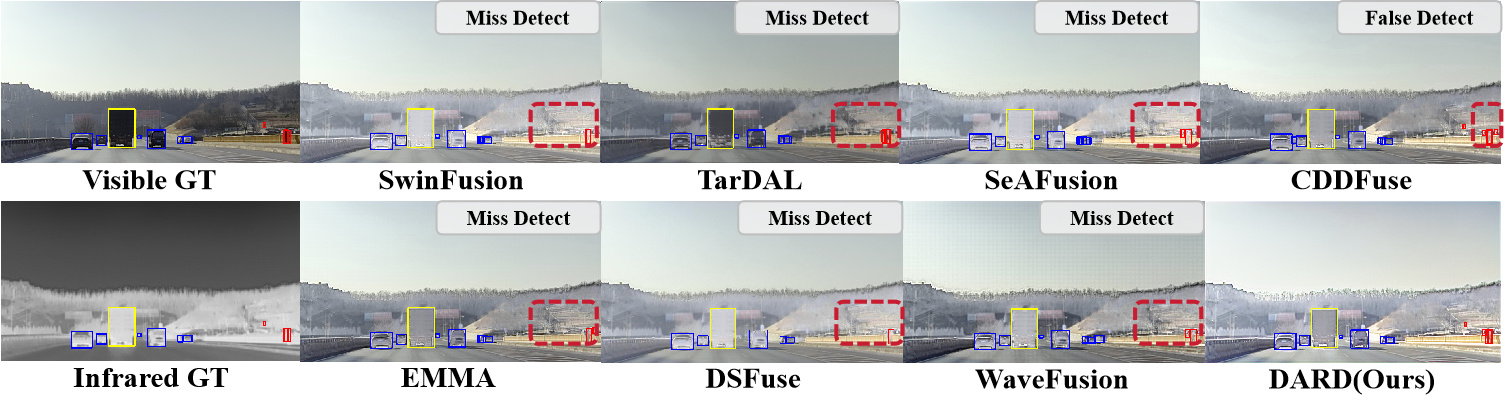}
    \caption{Qualitative object detection comparison on M$^{3}$FD using independently trained YOLO11n detectors. Red dashed boxes indicate regions containing missed or false detections.}
    \label{fig:detection}
\end{figure}

\subsection{Downstream Task Evaluation}
To further study the performance of fusion results in downstream vision tasks, we applied the fused images to object detection and semantic segmentation. To ensure fairness, we independently retrain the network for each task using the fusion results obtained from the corresponding method.

\noindent\textbf{Object Detection.}
We conduct the object detection experiment on M$^{3}$FD~\cite{liu2022target}, which provides annotations for six categories: people, cars, buses, lamps, motorcycles, and trucks. We split the dataset into training/validation/test sets in an $8:1:1$ ratio. For the fused dataset produced by each method, we independently train a YOLO11n detector~\cite{yolo11ultralytics} under the same experimental configuration. We use the class-wise AP and overall $\mathrm{mAP}@0.5$~\cite{everingham2015pascal} to evaluate the detection performance. As shown in Table~\ref{tab:detection}, DARD achieves the best overall detection performance. We further conduct detection experiments on the DroneVehicle dataset, where DARD also achieves the best detection performance of 0.7467 mAP. Qualitative comparisons are shown in Fig.~\ref{fig:detection}, the detection result obtained from the DARD-fused images is the most consistent with the ground truth, with the predicted target locations and categories closely matching the annotations. 

\begin{table}[t]
    \centering
    {\scriptsize
    \setlength{\tabcolsep}{4pt}
    \renewcommand{\arraystretch}{0.98}
    \begin{tabular}{@{}lccccccc@{}}
        \toprule
        Method & People & Car & Bus & Lamp & Mcycle & Truck & mAP@.5 \\
        \midrule
        SwinFusion & \underline{0.8008} & 0.9041 & \underline{\textbf{0.9497}} & 0.7769 & 0.6273 & 0.8164 & 0.8125 \\
        TarDAL & \underline{\textbf{0.8202}} & 0.9008 & \textbf{0.9479} & 0.7927 & 0.5877 & \underline{0.8317} & 0.8135 \\
        SeAFusion & \textbf{0.8095} & \underline{\textbf{0.9078}} & 0.9345 & 0.7656 & 0.5946 & 0.8028 & 0.8025 \\
        CDDFuse & 0.7975 & 0.9051 & 0.9400 & 0.7789 & 0.6264 & 0.8107 & 0.8098 \\
        EMMA & 0.7936 & \underline{0.9069} & 0.9455 & \textbf{0.8060} & 0.6293 & 0.8089 & 0.8150 \\
        DSFuse & 0.7995 & 0.9026 & \underline{0.9469} & 0.7746 & \underline{\textbf{0.6662}} & 0.8155 & \underline{0.8176} \\
        WaveFusion & 0.8003 & \textbf{0.9071} & 0.9293 & \underline{0.7992} & \underline{0.6404} & \textbf{0.8358} & \textbf{0.8187} \\
        \textbf{DARD} & 0.7914 & 0.9015 & 0.9350 & \underline{\textbf{0.8067}} & \textbf{0.6407} & \underline{\textbf{0.8521}} & \underline{\textbf{0.8212}} \\
        \bottomrule
    \end{tabular}}
    \caption{Object detection results on M$^{3}$FD at an IoU threshold of 0.5. Bold and underlined values indicate the \underline{\textbf{best results}}, bold values indicate the  \textbf{second-best results}, and underlined values indicate the \underline{third-best results}.}
    \label{tab:detection}
\end{table}

\begin{figure}[t]
    \centering
    \includegraphics[width=1.0\linewidth]{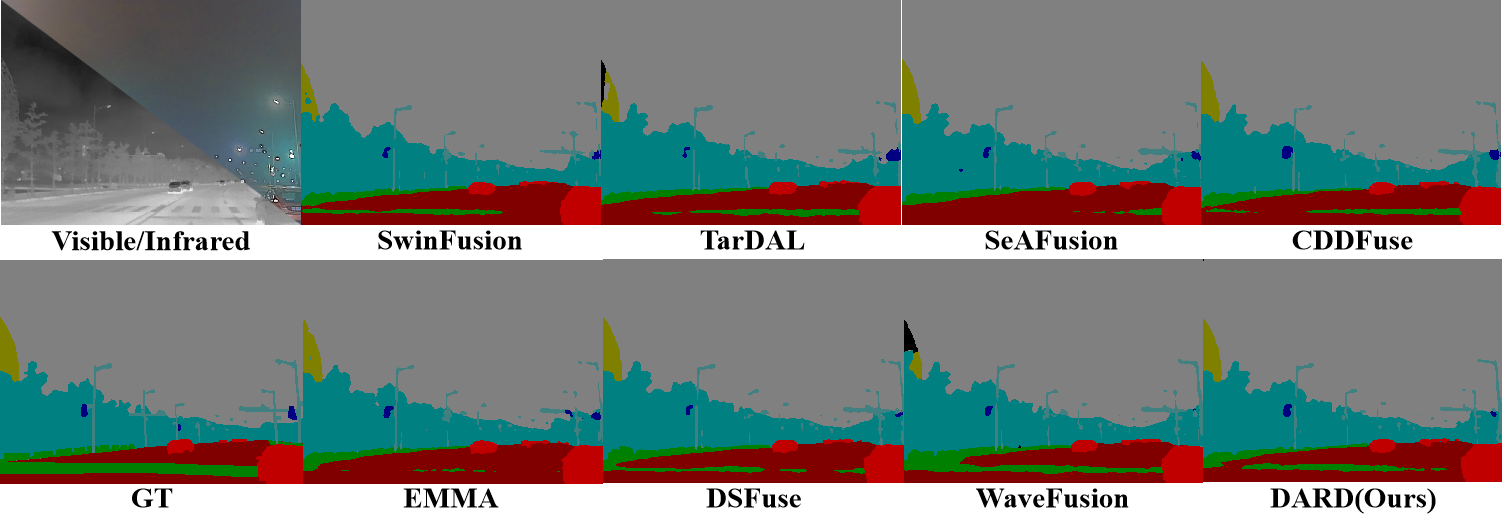}
    \caption{Qualitative comparisons on FMB using independently trained DeepLabV3+ models.}
    \label{fig:segmentation}
\end{figure}

\noindent\textbf{Semantic Segmentation.}
We conduct the semantic segmentation experiment on FMB~\cite{liu2023multi} dataset. We use the official test set for evaluation and others for training. Each fusion method is used to generate the corresponding fused images for all subsets, after which an independent DeepLabV3+ model~\cite{chen2018encoder} with a MobileNetV2 backbone~\cite{sandler2018mobilenetv2} is trained under the same experimental configuration. Table~\ref{tab:segmentation} reports the class-wise IoU for five representative categories--Road, Building, People, Car, and Motorcycle--together with mIoU computed over all 15 categories. Qualitative comparisons are shown in Fig.~\ref{fig:segmentation}, the segmentation model trained on DARD-fused images delineates the building regions and zebra crossings more accurately. These results indicate that DARD effectively preserves both high-level semantic cues and fine-grained structural details required for reliable scene parsing.

\begin{table}[t]
    \centering
    {\footnotesize
    \setlength{\tabcolsep}{3pt}
    \renewcommand{\arraystretch}{0.98}
    \begin{tabular}{@{}lcccccc@{}}
        \toprule
        Method & Road & Building & People & Car & Mcycle & mIoU \\
        \midrule
        SwinFusion & \underline{0.8769} & 0.6905 & 0.2699 & 0.7882 & 0.0491 & 0.3991 \\
        TarDAL & 0.8743 & \underline{\textbf{0.6933}} & \textbf{0.2799} & 0.7778 & 0.0514 & \textbf{0.4042} \\
        SeAFusion & \underline{\textbf{0.8799}} & 0.6926 & \underline{\textbf{0.2855}} & \underline{\textbf{0.7915}} & 0.0508 & 0.4028 \\
        CDDFuse & 0.8758 & 0.6882 & 0.2696 & 0.7867 & \underline{0.0526} & 0.4028 \\
        EMMA & 0.8756 & 0.6912 & 0.2688 & \textbf{0.7911} & 0.0461 & 0.3991 \\
        DSFuse & 0.8748 & \underline{0.6930} & \underline{0.2777} & \underline{0.7895} & 0.0497 & 0.4021 \\
        WaveFusion & 0.8758 & 0.6917 & 0.2633 & \underline{0.7895} & \textbf{0.0527} & \underline{0.4034} \\      
        \textbf{DARD} & \textbf{0.8793} & \underline{\textbf{0.6933}} & 0.2723 & 0.7888 & \underline{\textbf{0.0536}} & \underline{\textbf{0.4070}} \\
        \bottomrule
    \end{tabular}}
    \caption{Quantitative comparisons of segmentation  on FMB using DeepLabV3+ with a MobileNetV2 backbone. mIoU is computed over all 15 categories. \underline{\textbf{Best}}, \textbf{second-best}, and \underline{third-best} results are highlighted.}
    \label{tab:segmentation}
\end{table}

\subsection{Ablation Studies}
\label{sec:ablation}
We conduct ablation experiments on FMB dataset and report the results reported in Table~\ref{tab:ablation}. 

\begin{table}[t]
    \centering
    {\footnotesize
    \setlength{\tabcolsep}{3.5pt}
    \renewcommand{\arraystretch}{0.92}
    \begin{tabular}{@{}lccccccc@{}}
        \toprule
        Variant & EN & SD & SF & SCD & AG & CC & MS-SSIM \\
        \midrule
        I & \textbf{7.1} & \textbf{41.841} & \textbf{17.41} & \textbf{1.846} & 5.357 & \underline{\textbf{0.657}} & \underline{\textbf{1.095}} \\
        II & 7.07 & 40.849 & 16.667 & 1.821 & 5.311 & \textbf{0.656} & \textbf{1.089} \\
        III & 7.07 & 41.016 & 16.847 & 1.82 & 5.374 & 0.655 & \textbf{1.089} \\
        IV & 7.08 & 41.247 & 17.257 & 1.815 & \textbf{5.504} & 0.655 & 1.07 \\
        \textbf{full} & \underline{\textbf{7.15}} & \underline{\textbf{43.803}} & \underline{\textbf{17.976}} & \underline{\textbf{1.848}} & \underline{\textbf{5.594}} & 0.654 & 1.078 \\
        \bottomrule
    \end{tabular}}
    \caption{Ablation results on FMB. \underline{\textbf{Best}} and \textbf{second-best} results are highlighted. Variant I removes the DGM. Variant II removes the complete fusion module. Variant III removes the reaction term and Variant IV removes the diffusion term.}
    \label{tab:ablation}
\end{table}

\noindent\textbf{Difference-Guided Modulation.}
Variant I removes DGM and directly feeds the features extracted by the private encoder into DCRD. Compared with the full model, this variant exhibits lower EN, SD, SF, SCD, and AG, indicating that discrepancy-guided modulation helps the private features emphasize complementary information before reaction-diffusion evolution.


\noindent\textbf{Reaction-Diffusion Fusion.}
Variant II removes the complete DCRD fusion module and replaces it with feature concatenation followed by a convolution. The resulting degradation in EN, SD, SF, SCD, and AG demonstrates that a one-shot aggregation operator is insufficient to replace the progressive spatial propagation and cross-modal interaction modeled by DCRD.

\noindent\textbf{Reaction Term.}
Variant III removes the reaction term only. Its lower performance on the principal information-content and detail-preservation metrics verifies that the reaction process is important for exchanging complementary information between the visible and infrared states. The slight increases in CC, MS-SSIM do not compensate for the broader loss in information richness and structural details.

\noindent\textbf{Diffusion Term.}
Variant IV removes the diffusion term while retaining cross-modal reaction. The performance decreases on all metrics except CC, confirming that spatial diffusion contributes to propagating contextual information and preserving structural details. Taken together, the full model achieves the best results on EN, SD, SF, SCD, and AG, demonstrating that DGM, cross-modal reaction, and spatial diffusion are complementary components of the DARD.

\subsection{Analysis of the Iterative Learning}
\label{sec:controlled_fusion}

To assess whether the gains extend beyond recurrence alone, we replace DCRD with an iterative convolution variant using four updates ($N=4$). Table~\ref{tab:controlled_fusion} compares their fusion quality on the FMB dataset and Table~\ref{tab:computational_cost} shows that the two settings have comparable parameter counts and FLOPs.


\begin{table}[t]
    \centering
    {\scriptsize
    \setlength{\tabcolsep}{4pt}
    \renewcommand{\arraystretch}{1}
    \begin{tabular*}{\linewidth}{@{\extracolsep{\fill}}lccccccc@{}}
        \toprule
        Operator & EN & SD & SF & SCD & AG & CC & MS-SSIM \\
        \midrule
        Iterative Conv & 7.110 & 42.424 & 17.230 & 1.838 & 5.405 & \textbf{0.656} & \textbf{1.087} \\
        DCRD & \textbf{7.150} & \textbf{43.803} & \textbf{17.976} & \textbf{1.848} & \textbf{5.594} & 0.654 & 1.078 \\
        \bottomrule
    \end{tabular*}}
    \caption{Comparison with iterative convolution on FMB with four updates. Bold values indicate the better results.}
    \label{tab:controlled_fusion}
\end{table}

\begin{table}[!t]
    \centering
    {\small
    \setlength{\tabcolsep}{10pt}
    \begin{tabular}{@{}lccc@{}}
        \toprule
        Fusion operator & Params (M) & GFLOPs & Latency (ms) \\
        \midrule
        Iterative Conv & 16.298 & 437.201 & 76.614 \\
        DCRD & 16.380 & 431.923 & 85.485 \\
        \bottomrule
    \end{tabular}}
    \caption{Computational cost at $800\times600$ with four updates. Latency denotes the mean measured inference time.}
    \label{tab:computational_cost}
\end{table}




\section{Conclusion}

This paper presented DARD, a Difference-Aware Reaction-Diffusion framework that reformulates infrared and visible images fusion as the progressive evolution of coupled modality states. Its central innovation is a learnable, difference-controlled reaction-diffusion system: directional diffusion propagates structural information within each state, while cross-modal reaction enables bidirectional complementary exchange between states. Rather than treating modality discrepancy as an auxiliary feature, hierarchical SMDC controls evolution rates, directional diffusion weights, and reaction terms, while DGM enhances discrepancy-relevant private features before evolution. The resulting iterative dynamics explicitly model how multimodal information propagates and interacts instead of collapsing it through one-shot aggregation. Experiments on FMB, M$^{3}$FD, DroneVehicle, and MFNet datasets, together with object detection, semantic segmentation, and ablation studies, demonstrate strong fusion quality, cross-dataset generalization, downstream semantic utility, and the complementary contributions of the Difference-Aware Reaction-Diffusion framework.

\section*{Acknowledgments}
This work was supported in part by the Science and Technology Innovation Program of Xiongan New Area (Grant No.2025XAGG0039), in part by the National Natural Science Foundation of China (Grants 62506073, and 62436002), and in part by Tianjin Natural Science Funds for Distinguished Young Scholars under Grant 23JCJQJC00270. 

\bibliography{paperv1_references}

\end{document}